\pdfoutput=1
\documentclass[conference]{IEEEtran}
\usepackage{times}

\usepackage[numbers]{natbib}
\usepackage{multicol}
\usepackage{graphicx}
\usepackage{booktabs}
\newcommand{\sd}[1]{\,{\scriptsize$\pm$#1}}

\usepackage{xcolor}

\usepackage[bookmarks=true]{hyperref}

\hypersetup{
  pdftitle    = {EMBODY: From Egocentric Human Demonstrations to Whole-Body Humanoid Loco-Manipulation},
  pdfauthor   = {Ilyass Taouil, Jim Yun-Jin Li, Tuba Girgin, Angela Schoellig, Angela Dai, Majid Khadiv},
  pdfsubject  = {Robotics},
  pdfkeywords = {humanoid; loco-manipulation; egocentric video; retargeting; trajectory optimization}
}

\begin{document}

\DeclareRobustCommand{\OURS}{EMBODY}
\title{\OURS: From Egocentric Human Demonstrations to Whole-Body Humanoid Loco-Manipulation}

\author{\IEEEauthorblockN{Ilyass Taouil, Jim Yun-Jin Li, Tuba Girgin, Angela Schoellig, Angela Dai, Majid Khadiv}
\IEEEauthorblockA{Technical University of Munich, Germany}}

\maketitle

\begin{abstract}
Egocentric videos are a scalable source of everyday loco-manipulation demonstrations that anyone can record during daily life. Learning from them, however, requires reconstructing partially observed human--object interactions and adapting human motion to the robot's physical constraints. We present \OURS{}, to our knowledge the first method to produce physically plausible, dexterous whole-body loco-manipulation of both rigid and articulated objects for a humanoid, learned from egocentric videos alone. From a single video, \OURS{} reconstructs the person's motion, the objects, and their interactions at real-world scale in a common coordinate frame. Since a recording reveals no forces, an agent then assigns the most plausible physical parameters and repairs collision geometry that blocks or pushes joints, revising them until simulated tests show that the robot can move each object along its recorded trajectory within its torque limits. In the refined scene, a decoupled sampling-based trajectory optimization adapts the human motion to the humanoid: it first optimizes floating hands interacting with the objects, then brings the whole body into consensus with the hand motion, and finally refines the full trajectory jointly. On three videos recorded with Aria Gen~2 glasses, \OURS{} completes all three tasks, while a recent egocentric human-to-humanoid pipeline completes none, even with our reconstructed references. On eight clips from the HUMOTO dataset, decoupling increases completed runs from 19 to 38 out of 40. On a real G1, an RL policy tracking the optimized trajectory completes the cart task. 
\end{abstract}

\IEEEpeerreviewmaketitle

\section{Introduction}
\label{sec:introduction}
\begin{figure}[t]
    \centering
    \includegraphics{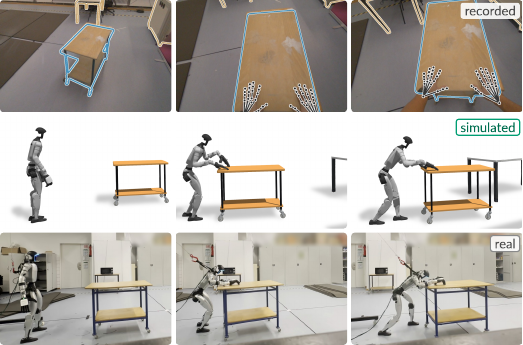}
    \caption{\textbf{From one egocentric recording to a real humanoid pushing a cart.} From smart-glasses video alone (top), \OURS{} reconstructs the wearer's motion and the cart's 3D model and trajectory at real-world scale, then optimizes this human--object reference into a physically plausible whole-body humanoid motion in simulation (middle), which a policy tracks on a real G1 (bottom).}
    \label{fig:teaser}
    \vspace{-4pt}
\end{figure}

Human demonstrations are a natural way to teach humanoid robots with dexterous hands versatile loco-manipulation skills, but collecting them at scale remains challenging. There are two ways to obtain them: by operating the robot (teleoperation), or by recording people performing the task themselves. Teleoperation yields robot actions directly, but it needs a robot on site and becomes difficult when the task combines walking, balancing, and manipulation. Recording people instead takes the robot out of the loop, but motion capture and third-person video still tie recording to cameras or sensors placed around the person. Smart glasses~\cite{kong2025aria2pilot} remove this last constraint: the camera is worn and moves with the person, recording the hands and nearby objects with no external setup, so demonstrations can be captured anywhere, during everyday activities (Fig.~\ref{fig:teaser}).

\begin{figure*}[t]
    \centering
    \includegraphics{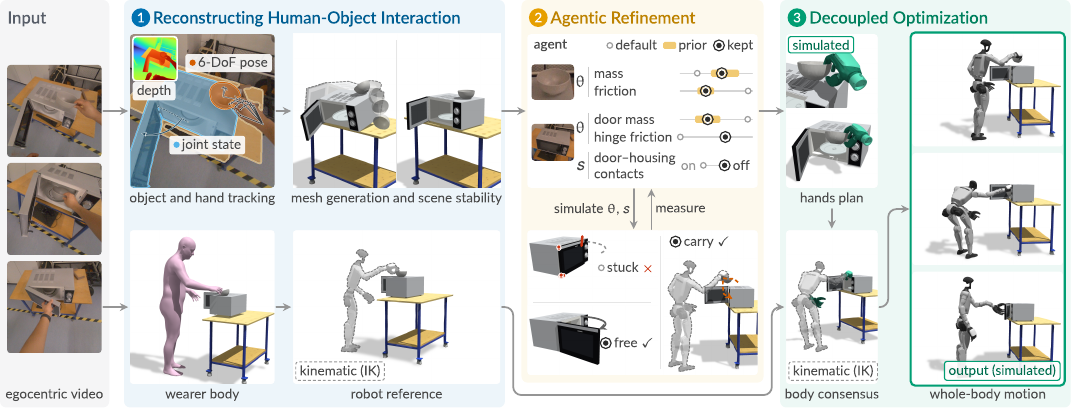}
    \caption{\OURS{} turns one egocentric recording into whole-body humanoid motion that reproduces how the objects moved, shown on the bowl task (the wearer carries a bowl to an open microwave, puts it inside, and closes the door). (1) Real2Sim (Sec.~\ref{sec:real_to_sim}) builds a simulation scene from the tracked objects and retargets the wearer to a kinematic robot reference; (2) an agent replaces implausible physical parameters and repairs blocked joints while the simulator checks that the G1 can replay the recorded interactions within its torque limits (Sec.~\ref{sec:physics}); (3) a decoupled optimization (Sec.~\ref{sec:sbto}) solves the hands with the objects first, then the whole body.}
    \label{fig:pipeline}
    \vspace{-4pt}
\end{figure*}

However, learning from these recordings requires reconstructing human motion and the physical scene from partial observations.
The camera rarely sees the legs, and it sees each object only partially. Interactions involving articulated objects are even harder, since their moving parts, joint axes and ranges, and interior geometry have to be recovered as well. The reconstructed motion and objects then need one shared real-world scale before the interaction can be adapted to the robot's kinematic and physical constraints.

Existing pipelines leave the objects out, restrict them to small rigid ones, require annotations, or assume that their models and physical parameters are given (Sec.~\ref{sec:related}). Our key insight is that a single recording contains enough information to produce whole-body loco-manipulation for a humanoid with dexterous hands, provided that the robot's motion is optimized to reproduce not only how the wearer moved but also how the objects moved. We build \OURS{} on three further observations, each validated in Sec.~\ref{sec:eval}. First, a model generated from the partial views of the glasses is off in scale and proportions, but fitting its per-axis scale and pose to appearance and depth places it accurately enough to define the physical task. Second, mass and friction cannot be identified without measured forces, and generated assets may have structural defects, but plausible parameters and a repaired structure under which the robot reproduces the recorded object motion within its torque limits are enough for the task to succeed. Third, since the hands carry most of the interaction, solving the hand--object problem first and the whole-body problem second completes long-horizon tasks on which optimizing the whole body at once often fails.

Our contributions are as follows:

\begin{itemize}
  \item \OURS{}, to our knowledge the first framework to produce physically plausible whole-body loco-manipulation of rigid and articulated objects for a humanoid with dexterous hands from a single smart-glasses recording.
  \item A reconstruction pipeline that turns the partial views of the glasses into simulation-ready rigid and articulated object models, recovering their scale, poses, and joint states accurately enough to define the physical task, without scanned assets or hand-built models.
  \item An agentic workflow that makes generated object models physically valid without force measurements, finding plausible physical parameters and repairing object structure so that the robot can reproduce the recorded object motion within its torque limits.
  \item A decoupled sampling-based trajectory optimization that completes long-horizon loco-manipulation by solving hand--object interactions first and then reconciling and refining the whole-body motion.
  \item Experiments on four Aria Gen~2 recordings and eight HUMOTO clips, in which \OURS{} completes the three recorded tasks on which a recent egocentric human-to-humanoid pipeline completes none, decoupling raises completion from 29 to 57 of 60 runs, and an RL policy tracking an optimized motion pushes a cart on a real G1.
\end{itemize}

\section{Related Work}
\label{sec:related}

\noindent\textbf{Humanoid loco-manipulation from human video.}
Existing egocentric-to-humanoid pipelines retarget human motion, often with additional body-worn trackers, but leave the objects out~\cite{shi2026egohumanoid, chen2026egohumanoidv2}. EgoHumanoid-V2~\cite{chen2026egohumanoidv2}, for instance, refines the motion tokens of the whole-body controller SONIC~\cite{luo2025sonic} so that the robot's palms follow those of a reference, without accounting for the objects. Methods that include objects require annotated object trajectories and contacts~\cite{weng2025hdmi}, reconstruct static scenes~\cite{allshire2025videomimic}, or assume given meshes~\cite{liu2026egoengine}. Closest to our setting, Ego2Sim2Humanoid~\cite{liu2026ego2sim2humanoid} also records with Aria Gen~2 glasses, but handles only small rigid tabletop objects, a bottle and a hat, and plans the grasp instead of reproducing the demonstrated one. \OURS{} handles rigid and articulated objects in tasks that require the whole body, such as pushing a cart, tucking in a chair, and closing a microwave door.

\noindent\textbf{Physically consistent retargeting.}
Physically consistent retargeting assumes object models, articulation, and physical parameters are already available~\cite{yang2025omniretarget, dhedin2026dynaretarget}. Physical parameter estimation methods use robot interactions or fit physical models to observed motion~\cite{he2026rigpi}, but an egocentric human demonstration provides no robot interaction data, and its unmeasured contact forces make parameters such as mass and friction ambiguous. \OURS{} therefore seeks plausible rather than identified parameters, under which the robot reproduces the recorded object motion within its torque limits.

\noindent\textbf{Object models from partial views.}
Native-3D generators estimate object scale and pose~\cite{sam3d2025, zadaianchuk2026reconstruction}. On casual egocentric images, these estimates are often inaccurate, even after refinement with ICP or a pose estimator~\cite{wen2024foundationpose}. \OURS{} instead fits a per-axis scale and pose to appearance and depth (Sec.~\ref{sec:assets}).

\section{Method}
\label{sec:method}

\label{sec:overview}

\OURS{} takes a single recording from Aria Gen~2 glasses~\cite{kong2025aria2pilot}, namely the RGB and front SLAM camera streams and, from Meta's Machine Perception Services (MPS), the SLAM trajectory of the glasses, their online calibration, and the hand landmarks. From these, \OURS{} produces a trajectory of a Unitree G1 humanoid with two Inspire RH56E2 hands, together with the trajectories of the objects it manipulates, that is dynamically feasible in MuJoCo~\cite{todorov2012mujoco} and moves the objects as the person did (Fig.~\ref{fig:pipeline}).
A task counts as \emph{completed} when the robot does not fall, lifts every object the person carried without dropping it, and leaves every object within 10~cm and every articulation within 0.1~rad of where the person left it.

\subsection{Reconstructing Human and Object Motion for Simulation}
\label{sec:real_to_sim}

To recover the wearer, we fit MANO~\cite{romero2017mano} to the MPS hand landmarks and complete the unseen body with EgoAllo~\cite{yi2024egoallo}, a motion prior that samples an SMPL-H~\cite{romero2017mano} body consistent with the head trajectory and the MPS wrist and palm poses.

\label{sec:objects}
For the objects, metric depth comes from FoundationStereo~\cite{wen2025foundationstereo} on the front pair of SLAM cameras, and the SLAM trajectory places all depth maps and object poses in one metric, gravity-aligned world frame. Each object is tracked in 6-DoF. SAM~3~\cite{carion2025sam3} segments it from its label, CoTracker3~\cite{karaev2024cotracker3} tracks points inside the mask, and a rigid fit with outlier rejection of these points, lifted onto the stereo depth, gives the object's pose in each frame.

\label{sec:assets}
Each object also needs a simulation model, rigid or articulated according to its category. Rigid objects are generated from a single frame by Fast-SAM3D~\cite{feng2026fastsam3d}, using our stereo depth. Since the generated mesh is off in proportions and pose, we place it by render-and-compare, matching renders to the image with RoMa~\cite{edstedt2024roma} and solving for pose and a per-axis scale. Applying the tracked poses to the placed mesh gives the object's reference trajectory.

Articulated objects are generated by Articraft~\cite{zhou2026articraft}, an LLM agent that writes the object as code. We ground its output in the object's accumulated depth and measured bounding box. The result is a MuJoCo model at the object's measured pose. We then estimate each joint's state per frame as the configuration that best explains the stereo depth.

\label{sec:scene}
Tracking errors and the estimated floor height leave objects floating above or sunk into their supports. Similar to REST3D~\cite{ma2026rest3d}, we therefore settle each object under gravity on the surface it rests on, bottom-up, and apply the same correction to its tracked motion, which gives a physically valid starting scene.

\label{sec:reference}
Finally, UMR~\cite{cao2026umr} retargets the human to the robot, penalizing penetration of the objects and keeping the robot above the floor. Because UMR infers contacts from the human hand, we anchor each robot hand to the surface patch that the MANO hand touched as the grasp began. At this stage, the result is only a kinematic reference, which guarantees neither balance nor a grasp that holds.

\subsection{Agentic Refinement of Asset Physics and Structure}
\label{sec:physics}

The reconstruction gives each object a shape, pose, and joints, but no physical parameters. A recording cannot reveal these parameters without force measurements, since the same motion can result from many combinations of parameters and unmeasured hand forces. We therefore seek the most plausible parameters under which the robot, within its torque limits, moves each object along its reference trajectory, and each object stays put whenever no hand touches it (Fig.~\ref{fig:pipeline}).

Every object has the same base parameters: the mass of each of its bodies and the sliding, torsional, and rolling friction of its contacts. Articulated objects add, for each joint, its damping, dry friction, and stiffness, and wheeled objects add the rolling resistance of their wheels. We collect these continuous values in
$\theta$. Beyond $\theta$, the refinement may also edit the collision model
$s$ of each object, for instance to remove overlapping geometry or false contacts between its
parts.

We test the parameters with short rollouts in MuJoCo, in which the robot itself is not simulated: each hand is a force on the object at its measured contact point, commanded to follow the recorded path.
Wherever a hand moves the object, the object must stay within 3\,cm and 0.1\,rad of its recorded path (0.1\,rad for a joint the hand turns), and wherever no hand touches it, it must stay in place.
Each test $c$ has an error $E_c(\theta, s)$ and a tolerance $\varepsilon_c$.
The hand forces are capped by what the G1 can support: at the retargeted pose, inverse dynamics makes the joint torques affine in the wrench $w$ that the hands apply,

\begin{equation}
    \tau(t, w) = \tau_0(t) + T(t)\,w, \qquad |\tau_i(t, w)| \le \bar\tau_i \ \ \forall i,
    \label{eq:torque}
\end{equation}

where $\tau_0$ is the torque of the robot's own motion, $T$ maps the wrench through the hand and foot contact Jacobians, and $\bar\tau_i$ is the limit of joint $i$. We then search for the most plausible parameters that pass every test:

\begin{equation}
    \min_{\theta,\, s}\ D(\theta, s \mid o)
    \quad \mathrm{s.t.} \quad E_c(\theta, s) \le \varepsilon_c \ \ \forall c,
    \label{eq:refine}
\end{equation}

where $D$ measures how implausible the parameters are for object $o$ as it appears in the recording. An agent judges $D$ from crops of the object, its measured extents, and its joints, while only the simulator evaluates the tests. It first replaces implausible values in the unrefined asset and removes parent contacts that block or push a joint (Fig.~\ref{fig:pipeline}). After each simulation, the agent sees which tests failed and, for each hand, the force the motion needed next to the largest force the robot can apply in that direction within its torque limits (Eq.~(\ref{eq:torque})). When a hand test fails, it finds what the needed force mostly comes from, such as the object's weight on a carry or the friction of a pushed cart, and lowers that parameter to the most plausible value the robot can still handle. When an untouched object moves, it raises its resistance instead, such as friction or joint damping. It then simulates again. The final values are kept only if every test passes.

\begin{figure*}[t]
  \centering
  \includegraphics[width=\textwidth]{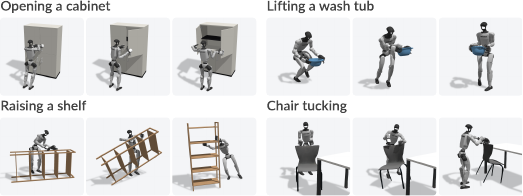}
  \caption{\textbf{Physically plausible whole-body motions optimized by \OURS{} in simulation.} Snapshots, left to right in time, simulated in MuJoCo on the G1. The references come from our reconstruction for two recordings (opening a cabinet, tucking in a chair) and from motion capture for two HUMOTO clips (lifting a wash tub, raising a shelf).}
  \label{fig:results}
  \vspace{-8pt}
\end{figure*}

\subsection{Decoupled Optimization with Consensus}
\label{sec:sbto}

We extend sampling-based trajectory optimization (SBTO)~\cite{dhedin2026dynaretarget} to dexterous hands and run it on the GPU for speed. As in SBTO, the decision variables are the targets of the robot's joint position, parameterized by knots, and the cost penalizes the distance of the robot's joints, base, torso, feet, and palms, and of each object's pose, to the reference. On our recordings, the cost also rewards the reconstructed contacts, namely each hand on the object it touches and each object on the surface it rests on. Every iteration samples 2048 target trajectories around the current mean, rolls them out in parallel in MuJoCo Warp, and refits the sampling distribution to the best ones.

In SBTO, every sample perturbs all joints at once and is scored on the whole motion. Over the whole body, a sample that improves the grasp at the expense of balance, or vice-versa, scores poorly, so a useful sample must find both a grasp and balance. Such samples become rare for a system with as many degrees of freedom as a humanoid with dexterous hands, and rarer still as tasks grow longer and richer in contact, so the number of samples needed grows quickly, and with a fixed budget the optimizer tends to keep the body on its reference while the object is left behind. Since the hands carry most of the interaction, we instead proceed in three stages: we solve the hands with the objects first, in a much smaller space, then fit the whole body to the resulting hand motion, and finally refine both together.

In the first stage, only the two hands and the objects are simulated. Each wrist floats freely under position control, and the fingers are actuated as on the robot, with 6 actuators per hand driving its 12 joints through 6 mimic joints. The result is a hands plan, namely simulated wrist, finger, and object trajectories that follow the recording.

In the second stage, a whole-body inverse kinematics problem places, for every frame, the robot's wrists on the wrist poses of the hands plan, while keeping the rest of the body close to the kinematic reference. The fingers and the objects are taken from the hands plan unchanged, so this consensus reference is still kinematic,
but its hands and objects come from a physical solution.

Finally, we run SBTO on the full robot around the consensus reference. The fingers start from the commands of the hands plan and every joint is still sampled, so the grasp can adapt to the body's motion.

\begin{figure*}[t]
  \centering
  \includegraphics{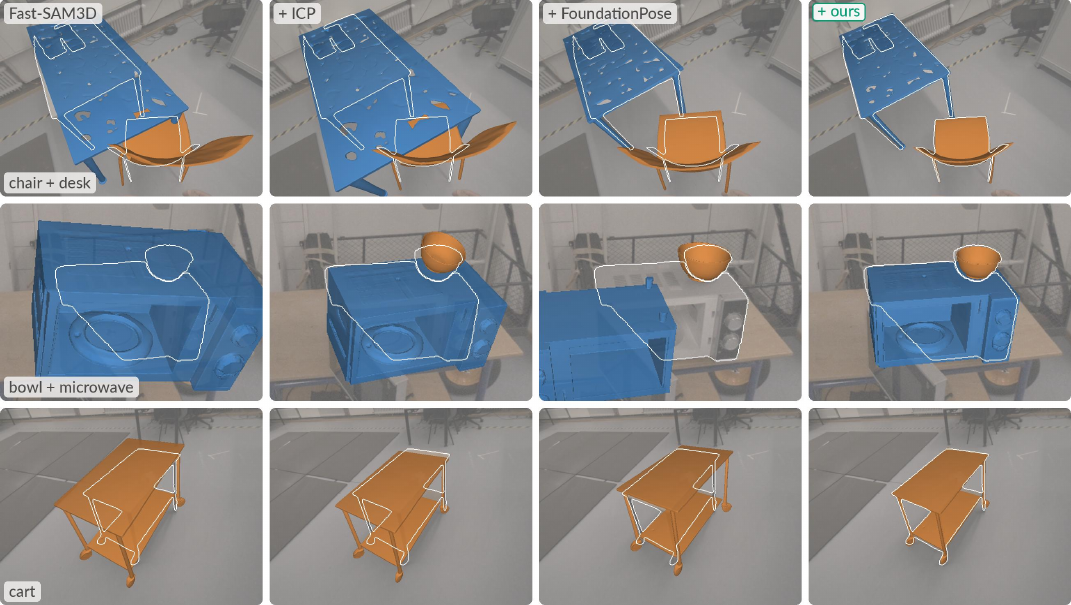}
  \caption{Placements of Fast-SAM3D meshes in a novel frame not given to any method, with the objects outlined in white. Objects of the same recording are shown together in different colours, and each is placed from its own single input view, the same for all methods.}
  \label{fig:placement}
  \vspace{-8pt}
\end{figure*}

\section{Experiments}
\label{sec:eval}

We evaluate on our own Aria Gen~2 recordings and on HUMOTO~\cite{lu2025humoto}. The recordings exercise the full pipeline on three tasks: carrying a bowl into a microwave and closing its door, pushing a cart, and carrying and tucking in a chair; a fourth, opening and closing a cabinet, is shown in Fig.~\ref{fig:results}. Eight HUMOTO clips add tasks for the optimization alone.

\noindent\textbf{A single recording is enough for whole-body loco-manipulation.}
From a single recording, \OURS{} reconstructs the person, the objects, and their motion, and produces successful whole-body motions on all three tasks (Fig.~\ref{fig:results}). We compare it with the released EgoHumanoid-V2 (EH-V2) alignment~\cite{chen2026egohumanoidv2}, which refines the motion tokens of the whole-body controller SONIC~\cite{luo2025sonic} so that the robot's palms follow those of a reference, without accounting for the objects. Since EH-V2 reconstructs no objects, we give it our kinematic reference and scenes. None of its runs completes a task (Table~\ref{tab:baselines}). These results show that a single recording contains enough information for a humanoid with dexterous hands to complete the recorded task, provided that the robot reproduces how the objects moved and not only how the person moved.

\begin{table}[t]
  \centering
  \caption{EH-V2 (three replays) and \OURS{} (five seeds), mean $\pm$ std.\ over all runs. $\bar e_{\mathrm{body}}$ is the MPKPE over 14 key bodies. Object errors to the measured motion are averaged over time ($\bar e$) or taken at the last frame ($e^{T}$). The bowl task averages bowl and door.}
  \label{tab:baselines}
  \footnotesize
  \setlength{\tabcolsep}{1.6pt}
  \begin{tabular}{@{}llccccc@{}}
    \toprule
     & & Body tracking & \multicolumn{2}{c}{Object tracking} & \multicolumn{2}{c}{Final object} \\
    \cmidrule(lr){3-3} \cmidrule(lr){4-5} \cmidrule(lr){6-7}
    Task & Method & $\bar e_{\mathrm{body}}\downarrow$ & $\bar e_{\mathrm{pos}}\downarrow$ & $\bar e_{\mathrm{rot}}\downarrow$
         & $e^{T}_{\mathrm{pos}}\downarrow$ & $e^{T}_{\mathrm{rot}}\downarrow$ \\
         & & (cm) & (cm) & ($^\circ$) & (cm) & ($^\circ$) \\
    \midrule

    Cart       & EH-V2 & 76.7\sd{2.4} & 49.6         & 3.6          & 168.2        & 11.6 \\
               & \OURS{} & \textbf{3.6}\sd{0.1} & \textbf{0.6}\sd{0.1} & \textbf{0.9}\sd{0.2} & \textbf{2.5}\sd{1.2} & \textbf{2.3}\sd{1.3} \\
    Chair      & EH-V2 & 36.9\sd{1.6} & 45.8\sd{1.8} & 43.0\sd{4.4} & 95.1\sd{3.2} & 114.7\sd{14.4} \\
               & \OURS{} & \textbf{5.4}\sd{0.4} & \textbf{2.0}\sd{0.1} & \textbf{12.3}\sd{0.9} & \textbf{4.8}\sd{2.4} & \textbf{17.4}\sd{10.5} \\
    Bowl       & EH-V2 & 34.2\sd{0.2} & 7.8\sd{0.2}  & 9.6\sd{0.7}  & 22.3\sd{0.6} & 39.4\sd{2.7} \\
               & \OURS{} & \textbf{3.5}\sd{0.2} & \textbf{0.9}\sd{0.2} & \textbf{1.8}\sd{0.3} & \textbf{2.6}\sd{1.3} & \textbf{2.3}\sd{2.4} \\
    \bottomrule
  \end{tabular}
\end{table}

\noindent\textbf{Partial views suffice to place objects accurately.}
Native-3D generators estimate object scale and pose~\cite{sam3d2025, zadaianchuk2026reconstruction}. On casual egocentric images, these estimates are often inaccurate, even after refinement with ICP or a pose estimator~\cite{wen2024foundationpose}. To test whether fitting to appearance and depth corrects them, we compare our render-and-compare placement (Sec.~\ref{sec:assets}) with the following baselines. We apply ICP, FoundationPose, and our placement to the meshes of Fast-SAM3D~\cite{feng2026fastsam3d}, and our placement also to those of RecGen~\cite{zadaianchuk2026reconstruction}.
Any6D~\cite{lee2025any6d} generates its own mesh. Every method receives the same single RGB frame, object mask, metric depth, and intrinsics.
We test on seven object instances from the recordings (a chair, a bowl, a microwave, and four tables), each from up to three automatically picked views without hand occlusion (15 in total) and with three seeds. As pseudo ground truth for the observed surface, we fuse the stereo depth over frames before the object moves, excluding those near the input views. On this surface, we report the median distance $d_{50}$ to the posed mesh and the fraction $R_5$ of points within 5~cm, and in eight novel views the fraction $V_{\mathrm{free}}$ of mesh pixels more than 2~cm in front of the measured depth and the median depth error $e_{\mathrm{depth}}$ within the object masks. ICP comes close to our surface distance but pushes the mesh through observed free space ($V_{\mathrm{free}}$ of 61\% against 15\%, Table~\ref{tab:placement}), visibly inflating the microwave and the desk (Fig.~\ref{fig:placement}). FoundationPose cannot correct the scale and stays at 7.5~cm. Our placement is the best on every metric for both generators and lowers the error of Fast-SAM3D from 6.7 to 0.9~cm. Fitting to appearance and depth thus places each object within about 1~cm.

\begin{table}[t]
  \centering
  \caption{Initial object scale and pose from a single RGB-D view, mean $\pm$ std.\ over three seeds of the mean over seven objects. $d_{50}$ (cm) and $R_5$ (\%) are measured on the observed surface, $V_{\mathrm{free}}$ (\%) and $e_{\mathrm{depth}}$ (cm) in eight novel views. 
  }
  \label{tab:placement}
  \footnotesize
  \setlength{\tabcolsep}{1.6pt}
  \begin{tabular}{@{}lcccc@{}}
    \toprule
     & \multicolumn{2}{c}{Observed surface} & \multicolumn{2}{c}{Novel views} \\
    \cmidrule(lr){2-3} \cmidrule(lr){4-5}
    Method & $d_{50}\downarrow$ & $R_5\uparrow$ & $V_{\mathrm{free}}\downarrow$ & $e_{\mathrm{depth}}\downarrow$ \\
    \midrule
    Fast-SAM3D~\cite{feng2026fastsam3d} & 6.69\sd{0.42} & 52.3\sd{2.0} & 78.9\sd{1.3} & 15.8\sd{0.2} \\
    \quad + ICP         & 1.17\sd{0.03} & 88.6\sd{0.3} & 61.2\sd{2.0} & 7.07\sd{0.73} \\
    \quad + FoundationPose~\cite{wen2024foundationpose} & 7.53\sd{3.0} & 60.6\sd{5.3} & 38.2\sd{1.8} & 11.9\sd{2.8} \\
    \quad + Ours        & \textbf{0.87}\sd{0.03} & \textbf{97.7}\sd{0.9} & \textbf{15.4}\sd{0.5} & \textbf{1.62}\sd{0.04} \\
    \midrule
    RecGen~\cite{zadaianchuk2026reconstruction} & 2.14\sd{0.26} & 82.7\sd{2.3} & 36.2\sd{3.2} & 3.75\sd{0.40} \\
    \quad + Ours        & \textbf{0.91}\sd{0.02} & \textbf{94.8}\sd{0.2} & \textbf{17.1}\sd{0.4} & \textbf{1.65}\sd{0.03} \\
    \midrule
    Any6D~\cite{lee2025any6d} & 7.42\sd{3.4} & 56.3\sd{8.1} & 23.5\sd{4.8} & 6.42\sd{3.8} \\
    \bottomrule
  \end{tabular}
\end{table}

\begin{figure}[t]
  \centering
  \includegraphics[width=\columnwidth]{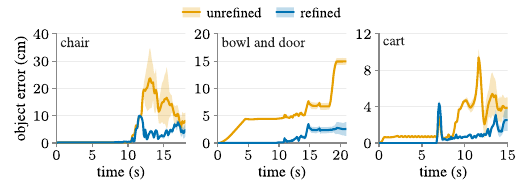}
  \caption{\textbf{Refinement lowers the object error over time.} Mean and std.\ over five whole-body seeds, with unrefined and refined parameters.}
  \label{fig:ab_refinement}
  \vspace{-8pt}
\end{figure}

\noindent\textbf{Refined parameters and structure let the robot complete the task.}
Across the three tasks, with five seeds each, the robot completes 9 of 15 runs with the unrefined parameters and 14 with the refined ones, which lower the mean object error from 5.7 to 2.0~cm on the chair, 2.3 to 0.7~cm on the cart, and 5.6 to 0.9~cm on the bowl task (Fig.~\ref{fig:ab_refinement}). Besides the parameters, the refinement also fixes errors in the generated geometry. For example, in the generated microwave, the door's collision shapes overlap the housing's hinge pins by 5~mm, so the untouched door drifts by up to 1.2~rad in 5~s and no run of the bowl task completes; the runs above exclude contacts between an object's parts and thus hide this defect. After the repair, the door drifts by less than 0.001~rad, and three of five runs complete. These results show that plausible parameters and a repaired geometry allow the robot to reproduce the recorded object motion and complete the task.

\begin{figure}[t]
  \centering
  \includegraphics[width=\columnwidth]{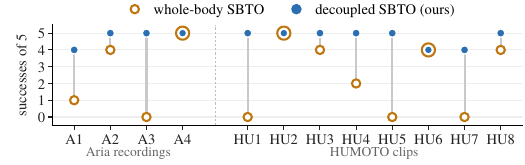}
  \caption{Decoupling, completed runs out of five seeds per task, on our recordings (A1--A4: bowl, cart, chair, cabinet) and eight HUMOTO clips (HU1--HU8: side table, bowl, basket, wash tub, chair, chair, trash can, tray).}
  \label{fig:ab_decoupling}
  \vspace{-4pt}
\end{figure}

\noindent\textbf{Decoupling raises completion.}
Decoupled SBTO completes 57 of 60 runs over our four recordings and the eight HUMOTO clips, against 29 for whole-body SBTO, which optimizes the whole body at once with the same scenes, references, cost, and settings (Fig.~\ref{fig:ab_decoupling}). It never completes fewer runs than whole-body SBTO, and the gap is largest where whole-body SBTO struggles: on the six tasks where whole-body SBTO fails in most runs, it completes only 3 of 30 runs, while decoupled SBTO completes 28. These are the tasks that involve lifting. Whole-body SBTO never lifts the chair off the floor, so the chair is never carried, and in three of five seeds it leaves the bowl on top of the microwave, while decoupled SBTO completes nine of these ten runs. On the cart and the cabinet, which are pushed or opened rather than lifted, both methods perform about equally well. Decoupling does not trade tracking for completion: where both complete a HUMOTO clip (18 seeds), they track the reference about equally well (body 6.4~cm for both, object 3.2 against 3.7~cm). Its three failures come from the bowl door left slightly open and two HUMOTO clips in which the object rests against the body, the limit of Sec.~\ref{sec:sbto}. These results show that solving the hands with the objects first and the whole body second completes tasks on which optimizing the whole body at once fails.

\section{Conclusion}
\label{sec:conclusion}

\OURS{} turns a single smart-glasses recording into physically plausible, dexterous whole-body loco-manipulation of rigid and articulated objects for a humanoid, without teleoperation, motion capture, scanned assets, or force measurements. It completes three recorded tasks on which a recent egocentric human-to-humanoid pipeline completes none. Our results suggest that transferring egocentric demonstrations to a humanoid requires objects placed at real-world scale, physical parameters that are plausible rather than identified, and an optimization that solves the hands before the whole body. Future work will extend the pipeline to more complex scenarios and deploy it on a real robot across more tasks.

\bibliographystyle{plainnat}
\bibliography{references}

\end{document}